\PassOptionsToPackage{table}{xcolor}
\documentclass[10pt,twocolumn,letterpaper]{article}
\usepackage[pagenumbers]{cvpr}
\usepackage{pifont}
\usepackage{mathtools}
\usepackage{microtype}
\usepackage{placeins}
\usepackage{tabularx}

\usepackage{amsmath,amsfonts,bm}

\def\eqref#1{equation~\ref{#1}}

\def\1{\bm{1}}

\DeclareMathAlphabet{\mathsfit}{\encodingdefault}{\sfdefault}{m}{sl}
\SetMathAlphabet{\mathsfit}{bold}{\encodingdefault}{\sfdefault}{bx}{n}

\definecolor{mygray}{RGB}{127,127,127}
\definecolor{mygreen}{RGB}{93,174,86}
\definecolor{dgreen}{RGB}{20,139,101}
\newcommand{\cmark}{\textcolor{dgreen}{\checkmark}}
\newcommand{\xmark}{\textcolor{red}{\ding{55}}}
\newcommand{\methodname}{Next-WAM}

\newcommand{\supplementref}[1]{\ref{supp-#1}}

\makeatletter
\renewcommand{\LenToUnit}[1]{\strip@pt\dimexpr#1\relax}
\newcommand{\thickhline}{%
  \noalign{\ifnum 0=`}\fi\hrule height 1pt
  \futurelet\reserved@a\@xhline
}
\makeatother
\newcommand{\tabincell}[2]{\begin{tabular}{@{}#1@{}}#2\end{tabular}}

\definecolor{cvprblue}{rgb}{0.21,0.49,0.74}
\usepackage[breaklinks,colorlinks,allcolors=cvprblue]{hyperref}
\hypersetup{pdftitle={Next-WAM: Any-to-any World Action Model for Robotic Manipulation}}

\title{Next-WAM: Any-to-any World Action Model for Robotic Manipulation}
\author{%
    Dongming Wu\textsuperscript{1,2},
    Xilin He\textsuperscript{1},
    Yijia Fan\textsuperscript{1},
    Hangjian Ye\textsuperscript{3},
    Jiaxu Wang\textsuperscript{1},
    Ryan Ji\textsuperscript{4},\\
    Shuo Jiang\textsuperscript{4},
    Runwei Guan\textsuperscript{5},
    Peiwen Sun\textsuperscript{1},
    Fei Zhou\textsuperscript{1},
    Chuang Yu\textsuperscript{1},
    Mingxing Wen\textsuperscript{6},
    Xiangyu Yue\textsuperscript{1\textdagger}\\[2pt]
    \small\textsuperscript{1}\,MMLab, The Chinese University of Hong Kong,
    \textsuperscript{2}\,CPII under InnoHK,
    \textsuperscript{3}\,Fudan University,
    \textsuperscript{4}\,NovaXBot,\\
    \small\textsuperscript{5}\,The Hong Kong University of Science and Technology (Guangzhou),
    \textsuperscript{6}\,China-Singapore International Joint Research Institute\\[3pt]
    \small\href{mailto:wudongming97@gmail.com}{\texttt{wudongming97@gmail.com}},
    \href{mailto:xyyue@ie.cuhk.edu.hk}{\texttt{xyyue@ie.cuhk.edu.hk}}
}
\renewcommand{\supplementref}[1]{\ref{#1}}
\newcommand{\ablationfloattype}{figure*}
\newcommand{\rolloutfigurebreak}{\par\vspace{6pt}\captionsetup{type=figure}}
\newcommand{\rolloutfigurewidth}{.97\linewidth}
\newcommand{\rolloutcaptiongap}{\par\vspace{3pt}}
\newcommand{\futurecaptiongap}{\par\vspace{-1mm}}

\begin{document}
\maketitle
{\renewcommand{\thefootnote}{\textdagger}\footnotetext{Corresponding author.}}
\begin{abstract}
Vision-Language-Action (VLA) models and World-Action Models (WAMs) have advanced robot manipulation by leveraging multimodal understanding and predictive modeling, respectively.
Nevertheless, both paradigms struggle to jointly reason over task intent, forecast visual outcomes, and output precise actions.
In this work, we introduce \textbf{Next-WAM}, an any-to-any World-Action Model that unifies these capabilities within a single multimodal framework.
Built upon a Mixture-of-Transformers (MoT) architecture, our model consists of understanding, generation, and action experts with disjoint parameters and structured joint attention. It fuses modality-specific encodings while enabling cross-modal information exchange.
Powered by this design, Next-WAM consumes visual history, produces subtask text as control guidance, predicts future observations, and outputs continuous action chunks.
Notably, by masking future-image latents from the action attention stream, Next-WAM leverages visual prediction to supervise control representations, without needing to generate future images at action inference time.
Trained without extra embodied pretraining, Next-WAM attains 98.4\% success on LIBERO and 72.5\% on LIBERO-Plus, outperforming Fast-WAM by 0.8\% and 21.0\%, respectively.
Real-robot experiments further validate Next-WAM's capacity to reason from task instructions for manipulation.
Source code and checkpoints will be made public.
\end{abstract}

\section{Introduction}

\begin{figure*}[t]
    \centering
    \includegraphics[width=\textwidth]{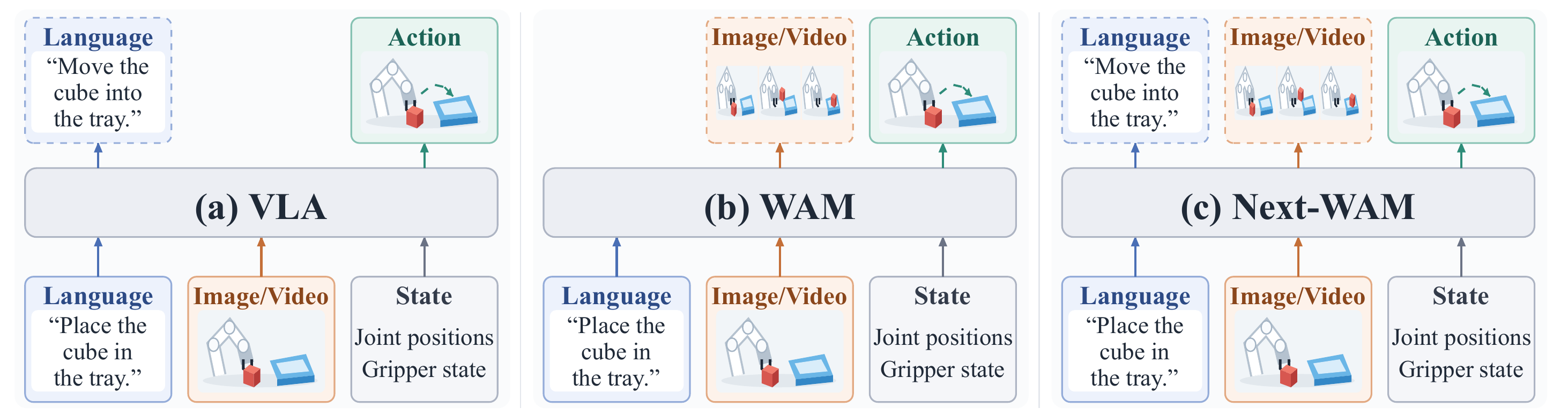}
    \vspace{-8mm}
    \caption{
        \textbf{Comparison of VLA, WAM, and Next-WAM.}
        (a) VLAs map visual observations, language instructions, and robot states
to actions, with some also generating language~\citep{lin2025onetwovla,zhao2025cot,huang2026thinkact}.
        (b) WAMs jointly model actions and future images or videos,
typically without explicit language generation~\citep{yuan2026fast,zhang2026imagewam}.
        (c) Next-WAM unifies visual, language, and action generation
with flexible multimodal conditioning.
    }
    \label{fig:motivation}

\end{figure*}

The ambition behind general-purpose agents is to enable machines to exhibit human-level perception, reasoning, and operation within real-world physical environments. Recent progress in embodied models has largely been driven by \textit{Vision-Language-Action (VLA)} policies~\citep {rt-1,rt-2,openvla,pi0,pi05,gr00t,lingbotvla}. These methods extend pretrained Vision-Language Models (VLMs) to map visual observations and language command directly to robot actions.
Subsequent approaches, such as ECoT~\citep{zawalski2024robotic}, OneTwoVLA~\citep{lin2025onetwovla}, and CoT-VLA~\citep{zhao2025cot}, incorporate explicit language reasoning into VLA models to guide action prediction,  as shown in Fig.~\ref{fig:motivation} (a).
However, direct action prediction provides limited supervision about how actions change the environment. It may therefore struggle to capture physical dynamics and long-horizon task structure~\citep{du2023learning,du2024video}.


\textit{World-Action Models (WAMs)}~\citep{vpp,pai2025mimic,motus,kim2026cosmos,ye2026world,yuan2026fast} extend action learning to include the prediction of future visual observations, as shown in Fig.~\ref{fig:motivation} (b).
These methods usually build on video generation models and can be broadly grouped into two categories.
Early works follow an imagine-then-execute paradigm, explicitly generating future visual trajectories and using an inverse dynamics model to infer actions from the imagined transitions~\citep{du2023learning,zhou2024robodreamer}.
Recent WAMs use future visual prediction as a training objective to learn physical priors and representations of interaction dynamics for action generation without requiring future generation at inference time~\citep{pai2025mimic,ye2026world}. Fast-WAM~\citep{yuan2026fast} further demonstrates efficient action generation through video co-training without requiring future imagination at inference time.

Despite substantial progress in WAMs, two challenges remain.
First, language often serves as a task condition rather than an
explicit reasoning process in WAMs. While future visual prediction helps
capture environmental dynamics, it does not directly express
instruction constraints, subtask decisions, or the semantic rationale
behind an action. Recent methods, including WoG~\citep{su2026world}
and BagelVLA~\citep{hu2026bagelvla}, incorporate world modeling
into VLAs, bringing text understanding and future visual
prediction into a shared framework. These advances motivate
a more explicit role for language reasoning in WAMs:
connecting anticipated visual outcomes with task-level decisions
that guide action generation.
Second, language reasoning, visual prediction, and action generation
have different representational requirements.
Language reasoning relies on semantic abstraction, whereas visual
prediction requires detailed spatial and temporal information,
and action generation requires precise continuous
control~\citep{wu2025janus,driess2025knowledge}.
Optimizing these tasks with fully shared parameters can introduce
interference, making it difficult to improve one capability without
compromising another.

To address these limitations, we introduce \textbf{Next-WAM}, an
\textit{any-to-any World-Action Model} supporting text, images,
videos, and actions as inputs and outputs
(Fig.~\ref{fig:motivation}(c)).
Next-WAM integrates language reasoning with visual prediction
and continuous control through three specialized experts.
Separate experts reduce interference between language reasoning,
visual prediction, and action learning, while joint attention
allows the action expert to draw on both semantic and visual context.
Motivated by Fast-WAM~\citep{yuan2026fast}, our model learns from future-image supervision without requiring
future-image generation during action inference. Table~\ref{tab:modality_comparison} compares the input and output modalities
of Next-WAM and existing methods.
This framework enables Next-WAM to support four key features:

\noindent\textbf{\underline{(1)} Visual History.}
Next-WAM combines past observations with the current image
to provide temporal context for control. This captures motion
cues and previously observed information that a single image
may not reveal.

\noindent\textbf{\underline{(2)} Text Reasoning.}
Next-WAM uses language as an explicit intermediate output for control.
Given instructions and visual observations, the understanding
expert generates subtask text to guide subsequent action prediction.

\noindent\textbf{\underline{(3)} Future Imagination.}
Next-WAM learns environmental dynamics through future-image
prediction during training. This objective shapes visual
representations without requiring future-image generation
during action inference.

\noindent\textbf{\underline{(4)} Action Prediction.}
Next-WAM combines semantic and visual context with proprioceptive
information to predict action chunks. It executes a prefix of
each chunk and replans from updated observations for closed-loop control.

We extensively evaluate Next-WAM in both simulation and real-world environments. On LIBERO, Next-WAM outperforms or matches baseline models, while transferring the LIBERO-trained policy to LIBERO-Plus further demonstrates its robustness. In real-world experiments, Next-WAM achieves superior performance on tasks requiring text-based reasoning, where baseline methods often struggle.
In summary, our contributions are threefold:

\begin{itemize}
\item We introduce \textbf{Next-WAM}, an \textbf{any-to-any World-Action Model} that supports flexible combinations of text, images, videos, and robot state/actions as inputs and outputs.
It unifies visual history, language reasoning, future imagination, and continuous control.

\item We develop a \textbf{three-expert architecture} with joint attention to reduce cross-task interference, enabling action generation guided by predictive visual supervision without requiring future-image generation at inference time.

\item Experiments on LIBERO, LIBERO-Plus, and real-world tasks demonstrate Next-WAM's \textbf{strong performance, transfer robustness}, and ability to handle complicated tasks requiring text-based reasoning.

\end{itemize}

\section{Related Works}

\noindent\textbf{Vision-Language-Action models (VLA).}
Vision-Language-Action (VLA) models learn to map visual observations and language instructions directly to executable robot actions. Pioneering works of this paradigm, including RT-1, RT-2 and OpenVLA, adopt Transformer architectures~\citep{vaswani2017attention} and tokenize continuous actions into discrete tokens~\citep{rt-1,rt-2,openvla}.
Subsequent models, including Diffusion Policy, $\pi$ series, GR00T, and LingBot-VLA, adopt diffusion or flow-matching decoders as their action heads, yielding continuous control trajectories via an iterative denoising process
~\citep{dp,pi0,pi05,gr00t,lingbotvla}.
Some follow-up studies further explore language reasoning by harnessing the reasoning capabilities of large language models, enabling robots to decompose long-horizon instructions, resolve ambiguous commands, and perform step-by-step planning before executing low-level actions~\citep{zhao2025cot,huang2026thinkact,ye2025vla,lin2025onetwovla,liu2026g0,liu2026last}.

More recently, several works have explored integrating VLA models with world modeling to improve action generation through future prediction. These approaches can be broadly categorized into two types: those predicting explicit future visual observations, and those predicting latent representations of future observations. The former includes GR-1~\citep{wu2024unleashing}, GR-2~\citep{cheang2024gr}, UP-VLA~\citep{zhang2025up}, WorldVLA~\citep{worldvla}, BagelVLA~\citep{hu2026bagelvla}, and RynnVLA-002~\citep{cen2025rynnvla}, which incorporate future image generation into VLA learning to capture environmental dynamics.
The latter includes FLARE~\citep{zheng2025flare}, VLA-JEPA~\citep{sun2026vla}, and WoG~\citep{su2026world}, which predict future latent representations to guide action generation.
\textit{Overall, VLA models primarily focus on action generation, with world modeling serving an auxiliary role, motivating more integrated World-Action Models (WAMs).}

\begin{table}[t]
    \scriptsize
    \centering
    \small
        \caption{
        \textbf{Comparison of different models on inputs and outputs.}
        T: Text; I: Image; V: Video. \cmark{} and \xmark{} indicate supported and unsupported modalities, respectively.
    }
    \vspace{-3mm}
    \setlength{\tabcolsep}{2pt}
    \renewcommand{\arraystretch}{1.0}

    \begin{tabularx}{\linewidth}{
        l *{6}{>{\centering\arraybackslash}X}
    }
        \toprule
        & \multicolumn{3}{c}{\textbf{Input}}
        & \multicolumn{3}{c}{\textbf{Output}} \\
        \cmidrule(lr){2-4}
        \cmidrule(lr){5-7}
        \textbf{Method}
        & T & I & V
        & T & I & V \\
        \midrule

        OpenVLA~\citep{openvla}
        & \cmark & \cmark & \xmark
        & \xmark & \xmark & \xmark \\

        $\pi_{0.5}$~\citep{pi05}
        & \cmark & \cmark & \xmark
        & \xmark & \xmark & \xmark \\

        OneTwoVLA~\citep{lin2025onetwovla}
        & \cmark & \cmark & \xmark
        & \cmark & \xmark & \xmark \\

        MEM~\citep{torne2026mem}
        & \cmark & \cmark & \cmark
        & \xmark & \xmark & \xmark \\

        BagelVLA~\citep{hu2026bagelvla}
        & \cmark & \cmark & \xmark
        & \cmark & \cmark & \xmark \\

        Fast-WAM~\citep{yuan2026fast}
        & \cmark & \cmark & \xmark
        & \xmark & \xmark & \cmark \\

        Image-WAM~\citep{zhang2026imagewam}
        & \cmark & \cmark & \xmark
        & \xmark & \cmark & \xmark \\

        \midrule
        \rowcolor{blue!6}
        \textbf{Next-WAM} (Ours)
        & \cmark & \cmark & \cmark
        & \cmark & \cmark & \cmark \\
        \bottomrule
    \end{tabularx}
    \label{tab:modality_comparison}
    \vspace{-3mm}
\end{table}

\noindent\textbf{World-Action Models (WAM).}
World-Action Models (WAMs) integrate world prediction and action generation, leveraging learned environmental dynamics for robot control.
Early works focus on video-based planning: UniPi~\citep{du2023learning} and RoboDreamer~\citep{zhou2024robodreamer} generate language-conditioned visual plans and recover executable actions through inverse dynamics.
Methods such as VidMan~\citep{wen2024vidman}, VPP~\citep{vpp}, mimic-video~\citep{pai2025mimic}, and GE-Act~\citep{liao2026genie} leverage dynamics information encoded within video models to generate actions without explicitly decoding future video frames.
Related approaches, including UVA~\citep{li2025unified}, UWM~\citep{zhu2025unified}, and Motus~\citep{motus}, emphasize joint generative modeling of video and actions, supporting multiple prediction tasks within a unified framework.
Building on large pretrained video models, DreamZero~\citep{ye2026world}, Cosmos Policy~\citep{kim2026cosmos}, and LingBot-VA~\citep{lingbotva} leverage learned spatiotemporal priors to improve generalization in robot control.
Notably, Fast-WAM~\citep{yuan2026fast} retains video supervision during training while bypassing future video generation during action inference. Follow-up methods~\citep{yu2026maskwam,cai2026ahawam,ma2026fasterwam,li2026wam4d,yuan2026dreamwam} further improve the robustness and efficiency of WAMs.
Complementary approaches, such as $\pi_{0.7}$~\citep{pi07}
and $\tau_0$-VLA~\citep{cai2026tau0}, augment VLA policies
with separate generative world models to provide visual subgoals.
\textit{Despite their strong performance, many of these approaches focus on visual dynamics and action generation, leaving the language reasoning capabilities of LLMs underexplored.}

\section{Method}
\label{sec:method}

\begin{figure*}[t]
    \centering
    \includegraphics[width=\linewidth]{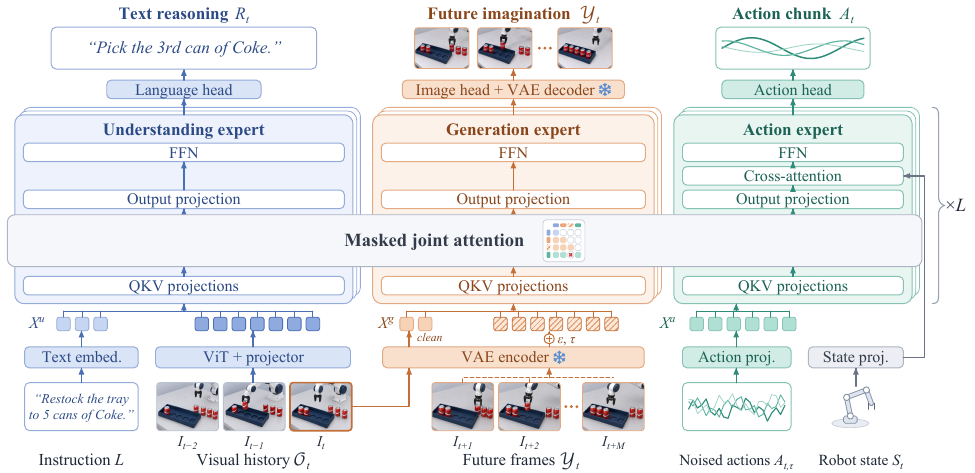}
    \vspace{-6mm}
    \caption{\textbf{Overview of Next-WAM.} It supports flexible combinations of text, images, videos, and robot states/actions as inputs and outputs.
    Three experts, \textit{i.e.}, understanding expert, generation expert, and action expert, unify language and visual understanding, future-image prediction, and continuous action generation within a Mixture-of-Transformers (MoT) architecture.
    Each expert uses separate query, key, and value projections and FFN, while exchanging information via structured joint attention. The attention mask is shown in Fig.~\ref{fig:attention_mask}.
    }
    \label{fig:method}

\end{figure*}

Next-WAM unifies language-visual understanding, future visual prediction, and continuous robot control via three interoperable experts, as visualized in Fig.~\ref{fig:method}.
We describe the three experts, token routing, and structured attention, followed by joint training and action generation.

\subsection{Problem Formulation}
\label{sec:problem_formulation}

At decision step $t$, the robot observes a natural language instruction $L$,
a sequence of $K$ images $\mathcal{O}_t=(I_{t-K+1},\ldots,I_t)$
sampled at fixed intervals, and a proprioceptive state $S_t$.
The robot policy requires predicting an action chunk
$A_t=(a_t,\ldots,a_{t+H-1})$:
\begin{equation}
\small
A_t\sim\pi_\theta(\cdot\mid L,\mathcal{O}_t,S_t).
\end{equation}
Beyond action prediction, our model supports future-image prediction
and optional text reasoning. Let
$\mathcal{Y}_t=(I_{t+1},\ldots,I_{t+M})$ denote the future image
sequence and $R_t$ the textual reasoning sequence. In the
language-supervised setting, the joint prediction is formulated as:
\begin{equation}
\small
(R_t,\mathcal{Y}_t,A_t)\sim
\pi_\theta(\cdot\mid L,\mathcal{O}_t,S_t).
\end{equation}
In the following, we describe the architecture of the any-to-any policy $\pi_\theta$ through three interacting experts for understanding, visual generation, and action prediction.

\subsection{Model Architecture}
\label{sec:model_architecture}

To support language reasoning, image generation, and action prediction
within a unified framework, \methodname{} adopts a
Mixture-of-Transformers (MoT) architecture~\citep{liang2024mixture}.
Each expert processes a dedicated token group with its own parameters,
while masked joint attention enables information exchange across groups.

\medskip
\noindent\textbf{Understanding expert.}
The understanding expert extracts semantic
context from language and visual observations. It processes the
instruction and observed image history as a sequence of tokens:
\begin{equation}
\small
X_t^{\mathrm{u}}=
[E_{\mathrm{text}}(L);
 E_{\mathrm{vis}}(I_{t-K+1});\ldots;E_{\mathrm{vis}}(I_t)],
\end{equation}
where $[\cdot;\cdot]$ denotes token concatenation.
$E_{\mathrm{text}}$ is the language model's token embedding layer,
and $E_{\mathrm{vis}}$ consists of the Qwen2.5-VL
ViT~\citep{bai2025qwen25vl} and an MLP projector that transforms visual
features.
These semantic visual tokens connect scene content with the task
instruction, while the observation history provides temporal context
for interpreting scene changes.
The resulting representations serve as semantic conditioning for
image and action generation through joint attention.
When subtask annotations are available, the expert
predicts $R_t$ autoregressively through a language head, allowing
intermediate task decisions to be expressed as text.

\medskip
\noindent\textbf{Generation expert.}
The generation expert models future visual observations using
continuous latent representations that preserve appearance and
spatial structure complementary to the understanding expert's
semantic features.
A frozen Wan2.2 VAE~\citep{wan2025} encodes the current and
future images:
\begin{equation}
\label{eq:generation_expert}
\small
X_t^{\mathrm{g}}=
[E_{\mathrm{vae}}(I_t);E_{\mathrm{vae}}(\mathcal{Y}_t)].
\end{equation}
The current-image latents remain clean and provide a visual
reference for future prediction, while future-image latents are
corrupted at flow-matching time $\tau$.
The latent features are linearly projected into the expert's
hidden space and augmented with position and noise-level embeddings.
For notational simplicity, Eq.~\ref{eq:generation_expert}
omits noise corruption and the latent-to-token projection.
Conditioned on the semantic context and current-image latents,
the expert predicts future-image latent velocities through a
linear output head. This prediction objective trains the model
to capture visual changes associated with robot interactions.

\medskip
\noindent\textbf{Action expert.}
The action expert predicts continuous actions, using a linear
projection to encode the noised action chunk into tokens:
\begin{equation}
\small
X_t^{\mathrm{a}}=E_{\mathrm{a}}(A_{t,\tau}),
\end{equation}
where $A_{t,\tau}$ denotes the action chunk corrupted at
flow-matching time $\tau$.
The proprioceptive state $S_t$ is linearly projected and supplied
through cross-attention.
With noise-conditioned Transformer blocks, this expert predicts
action velocities through an action output head.

\medskip
\noindent\textbf{Mixture-of-Transformers.}
The three experts maintain separate Transformer parameters
and exchange information through joint attention.
At each layer, let $X^e$ denote the token representations
of expert $e\in\{\mathrm{u},\mathrm{g},\mathrm{a}\}$.
Each expert computes its own queries, keys, and values:
\begin{equation}
\small
Q^e=X^eW_Q^e, \\
K^e=X^eW_K^e,\\
V^e=X^eW_V^e.
\end{equation}
These representations are concatenated across experts:
\begin{equation}
\begin{aligned}
\small
Q&=[Q^{\mathrm{u}};Q^{\mathrm{g}};Q^{\mathrm{a}}],\\
K&=[K^{\mathrm{u}};K^{\mathrm{g}};K^{\mathrm{a}}],\\
V&=[V^{\mathrm{u}};V^{\mathrm{g}};V^{\mathrm{a}}].
\end{aligned}
\end{equation}
Joint attention is then computed as:
\begin{equation}
\small
[U^{\mathrm{u}};U^{\mathrm{g}};U^{\mathrm{a}}]
=
\operatorname{softmax}\left(
\frac{QK^\top}{\sqrt{d_k}}+\mathcal{M}
\right)V,
\end{equation}
where $d_k$ is the attention head dimension and $\mathcal{M}$
controls token visibility.
Each expert processes its attention outputs with a separate output
projection and feed-forward network, using residual connections.
This preserves expert-specific parameters while enabling masked
information exchange.

\begin{figure}[t]
    \centering
    \small

    \includegraphics[width=\linewidth]{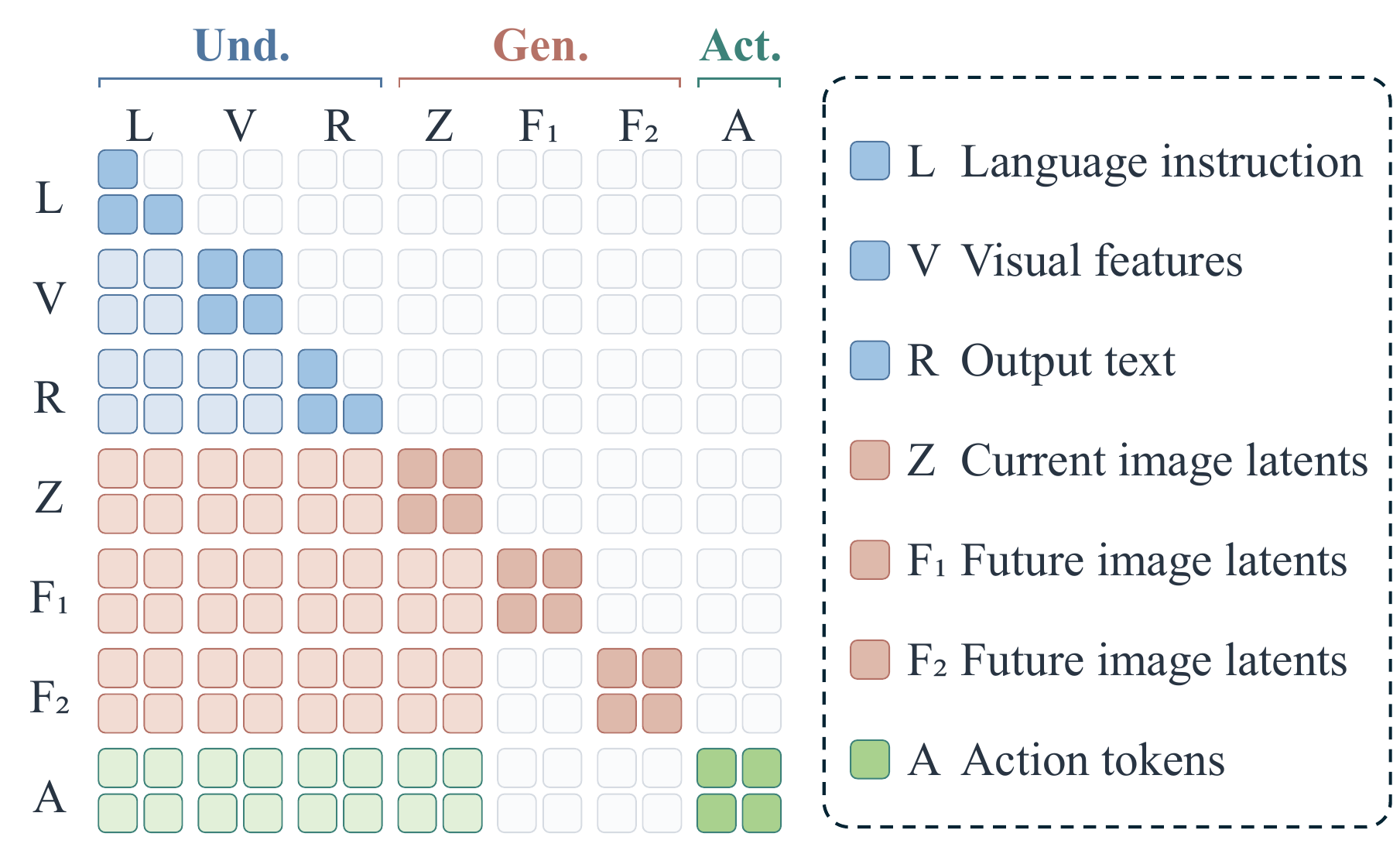}
\vspace{-6mm}
\caption{\textbf{Token visibility in joint attention.} Each row shows which token groups a query can attend to. Action tokens ($A$) attend to language and visual features ($L,V,R$), current-image latents ($Z$), and other tokens in the action chunk, but not to future-image latents ($F_1,F_2$). This mask allows future-image prediction to supervise training without requiring future images during action inference.}    \label{fig:attention_mask}

\end{figure}

\noindent\textbf{Token visibility.}
Motivated by Fast-WAM~\citep{yuan2026fast}, we retain future-image
supervision while masking future-image latents from action attention.
As shown in Fig.~\ref{fig:attention_mask}, action tokens
$X^{\mathrm{a}}$ attend to the understanding tokens
$X^{\mathrm{u}}$, the current-image latents in $X^{\mathrm{g}}$,
and all action tokens, but not to future-image latents.
Each future-image segment attends to $X^{\mathrm{u}}$,
the current-image latents, and itself.
Within the observed context, segments attend to preceding segments,
with causal attention within text segments and bidirectional
attention within visual segments.
Neither $X^{\mathrm{u}}$ nor $X^{\mathrm{g}}$ attends to
$X^{\mathrm{a}}$.
This token visibility design allows future-image supervision to improve visual representations
while avoiding future-image generation during action inference.

\subsection{Training Objective and Action Generation}
\label{sec:joint_training}

The three experts are trained jointly. The generation and action experts use conditional flow matching. For a clean target $x$ and noise $\epsilon\sim\mathcal{N}(0,\mathbf{I})$,
\begin{equation}
\small
x_{\tau}=(1-\tau)x+\tau\epsilon,
u=\epsilon-x,
\tau\in[0,1], \label{eq:flow_interpolation}
\end{equation}
with image and action times sampled independently. Each expert regresses its own velocity: the generation expert on future-image latents, and the action expert on the action chunk. Observed-image latents stay clean and receive no loss. When an output text $R_t=(r_1,\ldots,r_J)$ is available, the understanding expert predicts it autoregressively from the instruction and the segment-start image,
\begin{equation}
\small
\mathcal{L}_{\mathrm{text}}
=\frac{1}{J}\sum_{j=1}^{J} \log p_{\theta}(r_j\mid L,I^{\mathrm{s}},r_{<j}).
\end{equation}
Samples without output text omit this term. The joint objective is:
\begin{equation}
\small
\mathcal{L} =
\lambda_{\mathrm{img}}\mathcal{L}_{\mathrm{img}} + \lambda{_\mathrm{act}}\mathcal{L}{_\mathrm{act}} + \lambda{_\mathrm{text}}\mathcal{L}{_\mathrm{text}}, \label{eq:total_loss}
\end{equation}
where $\mathcal{L}{_\mathrm{img}}$ and $\mathcal{L}_{\mathrm{act}}$ are the mean squared velocity errors of the two flow-matching experts.

\noindent\textbf{Reason \& Act.}
To switch between subtask reasoning and
action generation, we designate two special control tokens, \emph{$\langle$Reason$\rangle$} and \emph{$\langle$Act$\rangle$}.
During training, the understanding expert learns to predict the
  control token from the instruction, current observation,
  proprioceptive state, and previous subtask.
  At inference, the model first selects a control token (see supplementary for more details).
  Predicting \emph{$\langle$Reason$\rangle$} generates a new subtask until the
  end-of-sequence token, while predicting \emph{$\langle$Act$\rangle$} generates
  an action chunk conditioned on the retained subtask.
  The subtask persists across policy calls until the model chooses
  to update it, enabling adaptive reasoning as execution progresses.

\noindent\textbf{Action generation.}
During inference, action chunks are sampled by integrating the action expert's predicted velocity from $\tau=1$ to $\tau=0$, starting from Gaussian noise.
The robot executes a prefix of the sampled action chunk and replans upon receiving new sensory observations.
Crucially, action inference requires no future-image generation.


  \section{Experiments}
  \label{sec:experiments}

\subsection{Implementation Details}
  \label{sec:implementation}

    \medskip
  \noindent\textbf{Simulation benchmarks.}
    We assess language-conditioned manipulation on
  LIBERO~\citep{liu2023libero} using Spatial, Object, Goal,
  and Long, with 10 tasks in each suite.
Next-WAM is trained on the original LIBERO demonstrations,
  \textit{without additional embodied pretraining}.
  Evaluation uses 50 rollouts per task.
  To test whether performance carries over to changed conditions,
  we evaluate the LIBERO-trained checkpoint directly on
  LIBERO-Plus~\citep{fei2025liberoplus}.

  \medskip
  \noindent\textbf{Real-robot tasks.}
  We also evaluate two task families on a dual-arm mobile
  robot equipped with one egocentric and two wrist-mounted
  cameras: \emph{Conditional Object Grasping}, and \emph{Coke Restocking}.
    \emph{Conditional Object Grasping} requires picking up the eggplant if an
  orange or a pear is present on the table, and picking up
  the mushroom if neither is present.
  The orange and pear serve as decision cues rather than
  grasp targets.
  \emph{Coke Restocking} specifies a
  target inventory, like ``Please restock 4 cokes''.
    The robot must add missing cans and stop replenishing once the target is reached.
  Unlike an isolated pick-and-place task, this setting tests
  the interpretation of a numerical goal and the tracking
  of completed transfers across successive action cycles.
  Our preliminary evaluation considers
  $0{\rightarrow}1$, $1{\rightarrow}3$, and $3{\rightarrow}5$.
    Each setting is evaluated over 10 trials.
  In summary, beyond low-level manipulation, these tasks probe
  text reasoning, like language-conditioned logical selection, and numerical goal tracking.

\begin{table*}[t]
\centering
\small
\caption{\textbf{Robustness comparison on LIBERO-Plus.}
We report success rates (\%) for each of the seven perturbation categories
and overall.
Our Next-WAM is evaluated directly using the LIBERO-trained checkpoint,
without further adaptation. P.T.\ denotes embodied pretraining.}
\vspace{-3mm}
\label{tab:libero-plus}
\resizebox{0.85\textwidth}{!}{
    \setlength\tabcolsep{4pt}
    \renewcommand\arraystretch{1.0}
\begin{tabular}{l|c|ccccccc|{c}}
\toprule
\textbf{Method} & \textbf{P.T.} & \textbf{Camera} & \textbf{Robot} & \textbf{Language} & \textbf{Light} & \textbf{Background} & \textbf{Noise} & \textbf{Layout} & \textbf{Overall} \\
\midrule
UniVLA~\citep{univla}              & \cmark & 1.8  & 46.2 & 69.6 & 69.0 & 81.0 & 21.2 & 31.9 & 42.9 \\
OpenVLA-OFT~\citep{openvlaoft}     & \cmark & 56.4 & 31.9 & 79.5 & 88.7 & 93.3 & 75.8 & 74.2 & 69.6 \\
$\pi_0$~\citep{pi0}                & \cmark & 13.8 & 6.0  & 58.8 & 85.0 & 81.4 & 79.0 & 68.9 & 53.6 \\
$\pi_0$-Fast~\citep{fast}       & \cmark & 65.1 & 21.6 & 61.0 & 73.2 & 73.2 & 74.4 & 68.8 & 61.6 \\
WorldVLA~\citep{worldvla}          & \cmark & 0.1  & 27.9 & 41.6 & 43.7 & 17.1 & 10.9 & 38.0 & 25.0 \\
FastWAM~\citep{yuan2026fast}            & \xmark  & 16.4 & 44.5 & 68.9 & 78.2 & 53.7 & 37.7 & 60.7 & 51.5 \\
\rowcolor{blue!6}
Next-WAM (Ours)                 & \xmark & 63.6 & 63.4 & 80.0 & 87.8 & 65.3 & 73.3 & 76.1 & 72.5 \\
\bottomrule
\end{tabular}}

\end{table*}

\begin{table}[t]
\centering
\small
\caption{\textbf{Performance comparison on LIBERO.}
We report success rates (\%) on the four
suites and their average. Embodied P.T.\ indicates whether a method
uses additional embodied pretraining.}
\vspace{-3mm}
\label{tab:comparison}
\resizebox{0.48\textwidth}{!}{
\setlength{\tabcolsep}{2.5pt}
\begin{tabular}{l|c|cccc|c}
\toprule
\textbf{Method} & \textbf{P.T.} & \textbf{Spatial} & \textbf{Object} & \textbf{Goal} & \textbf{Long} & \textbf{Avg.} \\
\midrule
OpenVLA~\citep{openvla}       & \cmark & 84.7 & 88.4 & 79.2 & 53.7 & 76.5 \\
$\pi_0$~\citep{pi0}          & \cmark & 96.8 & 98.8 & 95.8 & 85.2 & 94.1 \\
$\pi_{0.5}$~\citep{pi05}     & \cmark & 98.8 & 98.2 & 98.0 & 92.4 & 96.9 \\
LingBot-VA~\citep{lingbotva}   & \cmark & 98.5 & 99.6 & 97.2 & 98.5 & 98.5 \\
Motus~\citep{motus}           & \cmark & 96.8 & 99.8 & 96.6 & 97.6 & 97.7 \\
Fast-WAM~\citep{yuan2026fast}   & \xmark  & 98.2 & 100.0 & 97.0 & 95.2 & 97.6 \\
\rowcolor{blue!6}
Next-WAM (Ours)  & \xmark & 98.6 & 99.8 & 98.2 & 97.0 & 98.4\\
\bottomrule
\end{tabular}}

\end{table}

  \noindent\textbf{Training.}
  We initialize Next-WAM from the pretrained Lance-3B~\citep{fu2026lance} and attach an action
  expert with about 382M parameters.
  The action expert contains 36 Transformer blocks with hidden
  and feed-forward dimensions of 512 and 2048, respectively.
We train with AdamW for 10 epochs on LIBERO and 50k steps on real-robot tasks. We use an effective batch size of 128 across eight GPUs.
The VAE is frozen, and all remaining model parameters are optimized.
  More training details can be found in Appendix~\supplementref{sec:traininig_details}.

\medskip
\noindent\textbf{Inference.}
The default policy generates action chunks with 10 flow-matching integration steps.
To accelerate inference, we cache the layer-wise keys and values of the visual and language context during the first step and update only the action tokens in subsequent steps.
We further use CUDA Graphs for the initial joint forward pass and the remaining action integration loop to reduce kernel launch overhead.
The context cache is refreshed at each replanning cycle, and action prediction does not require future-image generation. More details about inference acceleration are in Supplementary.

\subsection{Main Results on Simulation}
  \label{sec:main_results}

\noindent\textbf{LIBERO.}
Table~\ref{tab:comparison} compares Next-WAM with
representative VLAs, such as OpenVLA~\citep{openvla}, $\pi_0$~\citep{pi0}, $\pi_{0.5}$~\citep{pi05}, LingBot-VA~\citep{lingbotva},  and WAMs, such as Motus~\citep{motus} and Fast-WAM~\citep{yuan2026fast}.
Next-WAM achieves an average success rate of 98.4\%,
with 98.6\%, 99.8\%, 98.2\%, and 97.0\% on Spatial,
Object, Goal, and Long, respectively.
It obtains the highest average among the compared methods
\textit{without embodied pretraining}.
Its average success rate is only 0.1\% below
that of LingBot-VA.
Compared with Fast-WAM~\citep{yuan2026fast}, Next-WAM improves average success by 0.8\%, demonstrating competitive manipulation performance.

\begin{figure*}[t]
\centering
\includegraphics[width=\linewidth]{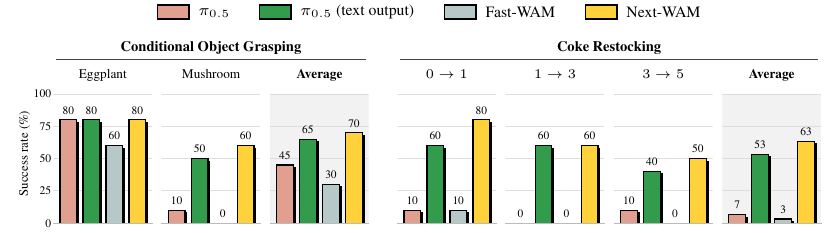}
\vspace{-8mm}
\caption{\textbf{Real-robot success rates.}
Each setting is evaluated over 10 trials. \textit{Conditional Object Grasping}
covers the eggplant and mushroom branches of the same instruction,
and \textit{Coke Restocking} covers three count settings. Each Average column
pools all trials of its task family.}
\label{fig:real_robot_tasks}
\end{figure*}

\noindent\textbf{LIBERO-Plus.}
Table~\ref{tab:libero-plus} evaluates robustness across
seven perturbation categories on LIBERO-Plus benchmark.
Next-WAM achieves 72.5\% aggregate success, the highest
reported overall score among the compared methods.
It outperforms Fast-WAM~\citep{yuan2026fast} by 21.0\%.
Next-WAM improves over Fast-WAM in every perturbation
category.
The largest gains occur under camera viewpoint changes
and sensor noise, where success increases from 16.4\%
to 63.6\% and from 37.7\% to 73.3\%, respectively.
These results show that the gains observed on standard
LIBERO are accompanied by broader robustness improvements.

\noindent\textbf{\textit{Visual history.}}
We vary the input image history while keeping the predicted
image at offset $32$, as shown in Table~\ref{tab:temporal_offset}. Using only the current image at offset $0$
achieves an average success rate of 98.4\%, whereas adding
images at offsets $[-8,-4]$ or $[-16,-8]$ yields 97.4\% in both
cases. Additional input history therefore has only a modest effect on
performance under the evaluated configurations.

\noindent\textbf{\textit{Future imagination.}}
To assess the contribution of future-image supervision, we set the image-generation loss weight to zero (first row of Table~\ref{tab:temporal_offset}).
Average success on LIBERO drops from 98.4\% to 96.4\%, suggesting that future-image supervision improves policy performance.
This is consistent with the findings of Fast-WAM~\citep{yuan2026fast}, which also reports lower success rates when future-video supervision is removed.
Moreover, we visualize the future imagination when validating on LIBERO. As seen in the supplementary material, the model forecasts plausible scene evolution and viewpoint changes induced by robot movement. 

Further, we examine whether denser future supervision affects performance (last row of Table~\ref{tab:temporal_offset}).
Given the current frame at offset $0$, we predict future frames at offsets $4, 8, \ldots, 32$.
This variant achieves an average success rate of 97.2\% on LIBERO, compared with 98.4\% when predicting only the frame at offset $32$.

\begin{table}[t]
    \centering
\caption{\textbf{Visual history and future imagination on LIBERO.} Offsets are relative to the current frame ($0$): nonpositive offsets denote input frames and positive offsets denote prediction targets.}

    \label{tab:temporal_offset}
    \vspace{-3mm}
    \small
    \resizebox{0.48\textwidth}{!}{
    \setlength{\tabcolsep}{6pt}
\begin{tabular}[t]{r@{}l|cccc|c}
    \toprule
    \multicolumn{2}{l|}{\textbf{Input/Predictions}} & \textbf{Spatial} & \textbf{Object} & \textbf{Goal} & \textbf{Long} & \textbf{Avg.} \\
    \midrule
    $[$ & $0]$ & 97.4 & 99.4 & 95.6 & 93.2 & 96.4\\
    \rowcolor{blue!6}
    \multicolumn{2}{l|}{\hphantom{$[-16,-8,$}\llap{$[$}$0,32]$}          & 98.6 & 99.8 & 98.2 & 97.0 & 98.4 \\
    $[-8,-4,$ & $0,32]$    & 96.2 & 99.8 & 97.2 & 96.6 & 97.4 \\
    $[-16,-8,$ & $0,32]$   & 98.0 & 99.8 & 95.6 & 96.2 & 97.4 \\
    $[$ & $0,4,\ldots,32]$ & 98.4 & 99.4 & 97.8 & 93.4 & 97.2 \\
    \bottomrule
\end{tabular}}

\end{table}

\providecommand{\ablationfloattype}{table*}
\begin{\ablationfloattype}[t]
    \captionsetup{type=table}
    \centering
    \caption{\textbf{Ablation studies on LIBERO.} Success rates (\%) are reported for each suite and their average.}
    \label{tab:ablation}
    \vspace{-3mm}
    \begin{subtable}[t]{.30\linewidth}
        \centering
        \caption{Action expert parameter count.}
        {\fontsize{8.5}{10}\selectfont
        \setlength{\tabcolsep}{1.5pt}%
            \begin{tabularx}{\linewidth}[t]{lcc *{3}{>{\centering\arraybackslash}X}}
                \toprule
                \textbf{AE} & \textbf{Spatial} & \textbf{Object} & \textbf{Goal} & \textbf{Long} & \textbf{Avg.} \\
                \midrule
                0.2B & 96.6 & 98.8 & 91.0 & 82.2 & 92.1 \\
                \rowcolor{blue!6}
                0.4B & 98.6 & 99.8 & 98.2 & 97.0 & 98.4 \\
                1.0B & 98.0 & 99.6 & 97.8 & 93.2 & 97.2 \\
                \bottomrule
            \end{tabularx}%
        }

        \label{tab:capacity_ablation}
    \end{subtable}\hspace{8bp}%
    \begin{subtable}[t]{.30\linewidth}
        \centering
        \caption{Future-image loss weight.}
        \label{tab:visual_prediction_ablation}
        {\fontsize{8.5}{10}\selectfont
        \setlength{\tabcolsep}{1.5pt}%
        \begin{tabularx}{\linewidth}[t]{lcc *{3}{>{\centering\arraybackslash}X}}
            \toprule
            $\lambda_{\mathrm{img}}$ & \textbf{Spatial} & \textbf{Object} & \textbf{Goal} & \textbf{Long} & \textbf{Avg.} \\
            \midrule
            \rowcolor{blue!6}
            1.0 & 98.6 & 99.8 & 98.2 & 97.0 & 98.4 \\
            0.5 & 97.4 & 98.6 & 97.2 & 92.4 & 96.4 \\
            0.0 & 97.4 & 99.4 & 95.6 & 93.2 & 96.4\\
            \bottomrule
        \end{tabularx}
        }
    \end{subtable}\hspace{8bp}%
    \begin{subtable}[t]{\dimexpr\linewidth-.30\linewidth-.30\linewidth-16bp\relax}
        \centering
        \caption{IDM variant.}
        {\fontsize{8.5}{10}\selectfont
        \renewcommand{\arraystretch}{1.3333}%
        \setlength{\tabcolsep}{1.5pt}%
            \begin{tabularx}{\linewidth}[t]{lcc *{3}{>{\centering\arraybackslash}X}}
      \toprule
      \textbf{Policy} & \textbf{Spatial} & \textbf{Object} & \textbf{Goal} & \textbf{Long} & \textbf{Avg.} \\
      \midrule
      \rowcolor{blue!6}
      Next-WAM      & 98.6 & 99.8 & 98.2 & 97.0 & 98.4 \\
      Next-WAM-IDM  & 97.4 & 99.6	& 97.2 & 95.0 & 97.3 \\
      \bottomrule
    \end{tabularx}

        }
        \label{tab:IDM_ablation}
    \end{subtable}
\end{\ablationfloattype}

\subsection{Main Results on Real Robot}
\noindent\textbf{Real-robot evaluation.}
We test $\pi_{0.5}$~\citep{pi05}, Fast-WAM~\citep{yuan2026fast}, and Next-WAM on two real-robot tasks: \emph{Coke Restocking} and \emph{Conditional Object Grasping}.
For $\pi_{0.5}$, we evaluate two settings: one that outputs only actions and one that also generates subtask text during execution ($\pi_{0.5}$ with text output).
Fast-WAM accepts language instructions as input but does not generate text, so we evaluate it only in the action-only setting.

As shown in Fig.~\ref{fig:real_robot_tasks}, Next-WAM outperforms both $\pi_{0.5}$ and Fast-WAM on \emph{Conditional Object Grasping} and \emph{Coke Restocking}.
Subtask prediction improves $\pi_{0.5}$ on both tasks, but it still trails Next-WAM by 5 and 10 percentage points, respectively. 
These results suggest that text reasoning is important for WAMs on tasks requiring conditional decision-making or task-progress tracking.


\noindent\textbf{\textit{Text reasoning.}}
Fig.~\ref{fig:real_robot_rollouts} shows the subtasks Next-WAM generates during real-robot rollouts.
Triggered by the \emph{$\langle$Reason$\rangle$} and \emph{$\langle$Act$\rangle$} control tokens introduced in \S\ref{sec:joint_training}, the model produces natural-language subtasks to support logical object selection and numerical inventory counting.
For conditional object grasping, the model reasons over the presence or absence of visual cue objects to select the correct target.
For coke restocking, it keeps track of the current can inventory and stops replenishment once the target count is satisfied.
Next-WAM uses the current subtask to guide action generation until it predicts a new one.

\noindent\textbf{\textit{Future imagination.}}
Fig.~\ref{fig:coke_future_prediction} shows three examples from \emph{Coke Restocking}.
Given the current observation and the subtask it generates, Next-WAM predicts the scene two seconds ahead. The predicted views show the right gripper accurately approaching the target can.
Here, the subtask generated by our model reflects the current scene: it calls for picking the fourth can in the first two examples and the fifth can in the third.
During standard inference, the policy generates actions without predicting future images. Additional examples are provided in the supplementary material.

\providecommand{\rolloutfigurebreak}{\end{figure*}\begin{figure*}[t]}
\providecommand{\rolloutfigurewidth}{\linewidth}
\providecommand{\rolloutcaptiongap}{}
\providecommand{\futurecaptiongap}{\vspace{-6mm}}
\begin{figure*}[t]
\centering
\includegraphics[width=\rolloutfigurewidth]{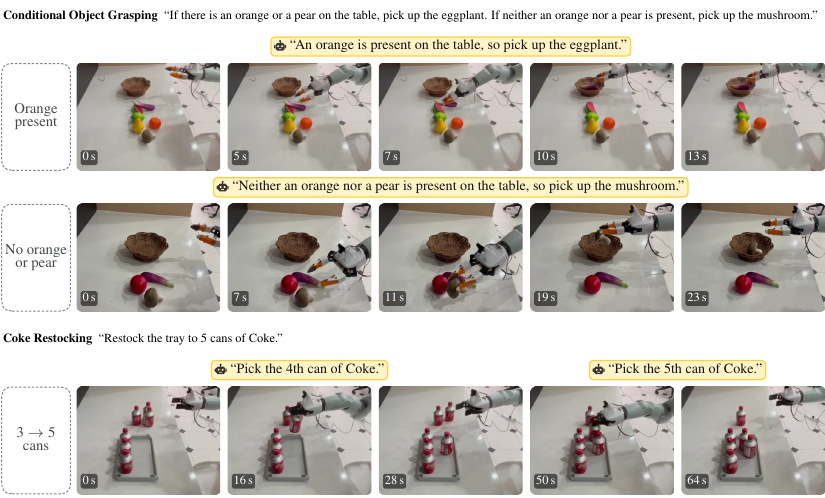}
\rolloutcaptiongap
\caption{\textbf{Real-robot rollouts of Next-WAM.}
Key frames from closed-loop policy executions. Timestamps are shown in the lower-left corner.
The robot icon marks subtask text generated by Next-WAM during execution.
The model dynamically adapts its reasoning to scene states.
For \textit{Conditional Object Grasping}, it selects eggplant when an orange is present, and mushroom otherwise for conditional grasping.
For \textit{Coke Restocking}, the generated subtask tracks the number of cans on the tray to enforce the target inventory.}
\label{fig:real_robot_rollouts}

\rolloutfigurebreak
    \centering
    \includegraphics[width=\rolloutfigurewidth]{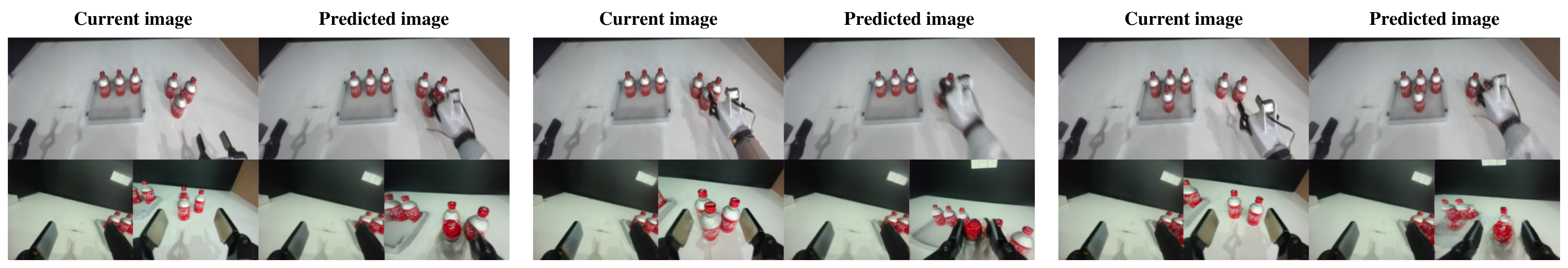}
    \futurecaptiongap
    \caption{\textbf{Future prediction on Coke Restocking.}
    Each pair shows the current observation (left) and the predicted view
    two seconds later (right). From left to right, the
    subtasks are to pick the fourth, fourth, and fifth can, respectively.
    }
    \label{fig:coke_future_prediction}
\end{figure*}

  \subsection{Ablation Study}
  \label{sec:ablation}

In this section, we perform a set of ablation experiments on the LIBERO benchmark.
Unless noted otherwise, all experiments adopt our default configuration with the 0.4B action expert.
More ablation results are in the supplementary.

  \noindent\textbf{Action-expert capacity.}
  We evaluate action experts with approximately 0.2B, 0.4B, and
  1.0B parameters, as shown in Table~\ref{tab:capacity_ablation}.
  These variants use hidden dimensions of 288, 512, and 1024,
  with corresponding feed-forward dimensions of 1152, 2048,
  and 4096.
  Their average success rates are 92.1\%, 98.4\%, and 97.2\%,
  respectively.
  The 0.4B expert achieves the highest success rate with fewer
  parameters than the 1.0B variant, and we therefore adopt it
  for our main experiments.

\noindent\textbf{Future-image supervision.}
Table~\ref{tab:visual_prediction_ablation} compares three future-image loss weights.
Reducing $\lambda_{\mathrm{img}}$ from 1.0 to 0.5 lowers average success from 98.4\% to 96.4\%, with the largest drop on Long (97.0\% to 92.4\%).
Removing future-image supervision entirely ($\lambda_{\mathrm{img}}=0$) also yields 96.4\% average success.
The default weight of 1.0 performs best among the settings.

\noindent\textbf{Conditioning on generated futures.}
We compare direct action prediction, \textit{i.e.}, our Next-WAM, with a variant
that uses an inverse dynamics model (IDM), \textit{i.e.}, Next-WAM-IDM.
Next-WAM-IDM first generates future-image latents, then uses them to predict actions.
Next-WAM-IDM achieves 97.3\% average success, compared with
98.4\% for Next-WAM (Table~\ref{tab:IDM_ablation}).
It performs slightly worse across all four LIBERO suites.
Thus, conditioning on generated futures provides no benefit
in this setting, and we use direct action prediction in our
main experiments.

\section{Conclusion and Discussion}

We introduced Next-WAM, an any-to-any World-Action Model that
brings visual history, text reasoning, future imagination,
and action prediction into a unified framework.
Three specialized experts exchange information through structured
joint attention, accommodating the distinct requirements of
multimodal understanding, visual prediction, and continuous control.
Future-image supervision contributes to representation learning,
while action inference proceeds without generating future images.
Without additional embodied pretraining, Next-WAM achieves
98.4\% success on LIBERO and 72.5\% on LIBERO-Plus,
demonstrating competitive manipulation performance and robustness
to environmental perturbations.
Real-robot evaluations further validate its online text reasoning
capabilities for logical object selection and numerical inventory tracking.

\noindent\textbf{Discussion.}
As World-action models (WAMs) extend vision-language-action (VLA) policies by focusing more on modeling physical dynamics, many of them do not generate explicit textual reasoning.
Next-WAM addresses this gap within a unified, any-to-any world-action model that supports flexible inputs and outputs of text, image, video, and robot state/action.
It achieves strong manipulation performance without additional embodied pretraining, but how to balance language reasoning, visual prediction, and action generation remains an open and long-standing question.
Moreover, the potential benefits of large-scale embodied pretraining for Next-WAM remain to be investigated. Future work will also explore more advanced compositional language reasoning, longer-horizon temporal contexts, and improved generalization across diverse manipulation tasks and robot embodiments.
\FloatBarrier

{
    \small
    \bibliographystyle{ieeenat_fullname}
    \bibliography{main}
}

\clearpage
\appendix
\setcounter{figure}{0}
\setcounter{table}{0}
\setcounter{equation}{0}
\renewcommand{\thefigure}{S\arabic{figure}}
\renewcommand{\thetable}{S\arabic{table}}
\renewcommand{\theequation}{S\arabic{equation}}
\renewcommand{\theHfigure}{supp.\arabic{figure}}
\renewcommand{\theHtable}{supp.\arabic{table}}
\renewcommand{\theHequation}{supp.\arabic{equation}}
\twocolumn[\centering\Large\bfseries Supplementary Material\par\vspace{1em}]
\section{LLM Usage Statement}
We used large language models to help write code, including plotting scripts,
and to edit the manuscript for grammar and clarity.
We developed the research ideas and methodology, interpreted the experimental
results, and reviewed all model-assisted code and edits.
We take responsibility for the final text, figures, code, and claims.

\section{Reason and Act Details}

Next-WAM tracks progress through a task by keeping a short description
of the robot's current subtask. Given the instruction and the latest
observation, the policy decides whether to revise this description
(Reason) or use it to guide the next actions (Act).

\noindent\textbf{Training.}
We train jointly on Reason and Act samples (Fig.~\ref{fig:reason_act}a).
On Reason samples, the understanding expert uses the previous subtask to
predict $\langle\mathrm{Reason}\rangle$ followed by the updated subtask.
On Act samples, the annotated current subtask is provided as input.
The understanding expert predicts $\langle\mathrm{Act}\rangle$, while the
generation and action experts condition on the current subtask to predict
the future image and action chunk, respectively.

\noindent\textbf{Inference.}
On each call, the policy uses the latest observation and the stored
subtask to select a control token. If it selects Reason, it generates a
revised description and stores it for the next call. If it selects Act,
it retains the description and predicts an action chunk conditioned on it.
In Coke Restocking (Fig.~\ref{fig:reason_act}b), the policy updates the
subtask to ``Pick the 4th can of Coke'' after picking the third can, then
uses that description on the next call to reach for the fourth.

\begin{figure*}[t]
    \centering
    \includegraphics[width=\textwidth]{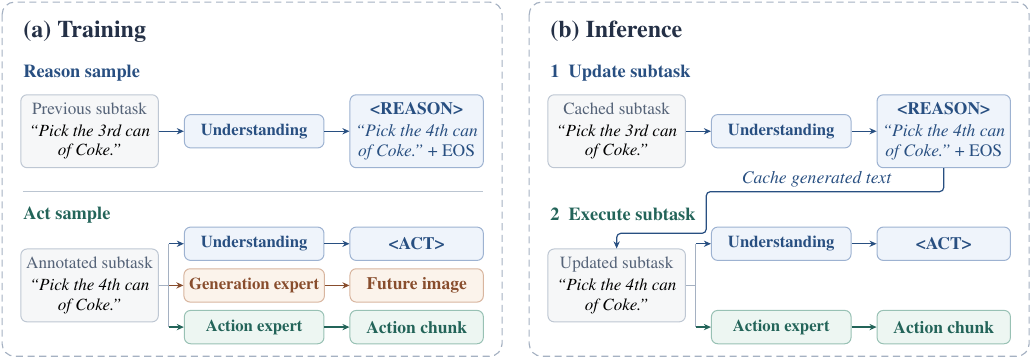}
    \caption{\textbf{Reason and Act during training and inference.}
    (a) On Reason samples, the policy predicts the updated subtask from the
    previous one. On Act samples, it predicts a future image and an action
    chunk given the annotated subtask.
    (b) At inference, Reason stores the updated subtask for the next Act
    call, which uses it to predict an action chunk.
    For clarity, the diagram shows only the subtask input.}
    \label{fig:reason_act}
\end{figure*}

\section{Training Details}
\label{sec:traininig_details}

We initialize Next-WAM from Lance-3B~\citep{fu2026lance} and add
an action expert with approximately 382M parameters. The expert
contains 36 Transformer blocks with hidden and feed-forward widths
of 512 and 2048, respectively. The VAE remains frozen during training.
We use eight GPUs with DeepSpeed ZeRO-1 and BF16 mixed
precision. A per-GPU batch size of 8 and two gradient accumulation
steps give an effective batch size of 128. We optimize with AdamW,
linearly warm up the learning rate for 500 steps. Table~\ref{tab:training_hyperparameters} summarizes
the default training configuration.

\begin{table}[htbp]
    \centering
    \small
    \caption{Training hyperparameters.}
    \label{tab:training_hyperparameters}
    \begin{tabular}{ll}
        \toprule
        \textbf{Parameter} & \textbf{Value} \\
        \midrule
        GPUs & 8 NVIDIA H100 \\
        Distributed strategy & DeepSpeed ZeRO-1 \\
        Mixed precision & BF16 \\
        Optimizer & AdamW \\
        Optimizer betas & $(0.9, 0.95)$ \\
        Learning rate & $10^{-4}$ \\
        Minimum learning rate & $10^{-6}$ \\
        Warmup steps & 500 \\
        Batch size per GPU & 8 \\
        Gradient accumulation steps & 2 \\
        Image / action loss weights & 1.0 / 1.0 \\
        Action flow shift (training / inference) & 5.0 / 5.0 \\
        \bottomrule
    \end{tabular}
\end{table}

\medskip
\noindent\textbf{LIBERO data.}
We jointly train on demonstrations from the Spatial, Object, Goal,
and Long suites for 10 epochs, without additional embodied
pretraining. Each camera view is resized to $224\times224$, and
the external and wrist views are concatenated horizontally.
The default configuration uses the current observation to predict
32 seven-dimensional actions and the image at offset $+32$.
An eight-dimensional proprioceptive state provides additional
conditioning. Actions and states use min--max normalization.
We retain training windows with padded trajectory endpoints.
The image and action experts are trained with flow matching,
with their loss weights both set to 1.0.

\noindent\textbf{Real-robot data.}
We combine an egocentric view with two wrist views. The egocentric
image is resized to $256\times320$, while each wrist image is
resized to $128\times160$. The wrist images are placed side by
side below the egocentric image, producing a $384\times320$
input. We train for 50,000 steps using AdamW.
Text prediction is
supervised only for samples with output-text annotations.
Table~\ref{tab:dataset_training} summarizes the image inputs and
training durations for the two settings.

\begin{table}[h]
    \centering
    \footnotesize
\setlength{\tabcolsep}{5pt}
    \caption{Dataset-specific input processing and training duration.
    }
    \label{tab:dataset_training}
    \begin{tabularx}{\linewidth}{@{}ll>{\raggedright\arraybackslash}X@{}}
        \toprule
        \textbf{Parameter} & \textbf{LIBERO} & \textbf{Real-robot tasks} \\
        \midrule
        Camera views & External + wrist & Egocentric + two wrists \\
        View layout & Horizontal & Egocentric above wrist pair \\
        \tabincell{l}{Combined image\\resolution} & $224\times448$ & $384\times320$ \\
        Training duration & 10 epochs & 50,000 steps \\
        \bottomrule
    \end{tabularx}
\end{table}

\section{Additional Ablation Studies}
\label{sec:additional_ablations}

Table~\ref{tab:additional_ablations} reports additional LIBERO ablations
using the 0.4B action expert.
The default policy predicts $H=32$ actions and
executes $E=10$ actions before replanning.

\medskip
\noindent\textbf{Action horizon and replanning.}
At $H=32$, reducing the executed prefix from 10 to 8 or 5 actions
lowers average success from 98.40\% to 97.85\% and 96.20\%,
respectively. The largest decline occurs on Long, from 97.00\%
to 92.00\% with $E=5$. At $H=16$, executing 10 actions also
outperforms executing 8 (98.20\% versus 97.50\%).

\medskip
\noindent\textbf{Flow shift.}
Setting the action flow shift to 1 during training and inference
reduces average success to 96.95\%, a decrease of 1.45\%. The largest losses occur on Goal and Long, favoring the
default shifted schedule in this comparison.

\begin{table}[h]
    \centering
    \footnotesize
    \setlength{\tabcolsep}{2pt}
    \caption{\textbf{Additional ablations on LIBERO.}
    $H$ denotes the predicted action horizon and $E$ the number of
    executed actions before replanning. Unless specified, each row
    uses the default settings.}
    \label{tab:additional_ablations}
    \begin{tabular*}{\linewidth}{@{\extracolsep{\fill}}lccccc@{}}
        \toprule
        \textbf{Configuration} & \textbf{Spat.} & \textbf{Obj.} & \textbf{Goal} & \textbf{Long} & \textbf{Avg.} \\
        \midrule
        Default ($H=32$, $E=10$) & 98.60 & 99.80 & 98.20 & 97.00 & \textbf{98.40} \\
        \midrule
        $H=32$, $E=8$           & 98.80 & 99.80 & 98.00 & 94.80 & 97.85 \\
        $H=32$, $E=5$           & 98.40 & 96.80 & 97.60 & 92.00 & 96.20 \\
        $H=16$, $E=10$          & 98.60 & 99.80 & 98.00 & 96.40 & 98.20 \\
        $H=16$, $E=8$           & 98.40 & 99.40 & 98.20 & 94.00 & 97.50 \\
        \midrule
        Flow shift $1$          & 98.20 & 99.60 & 96.40 & 93.60 & 96.95 \\
        \bottomrule
    \end{tabular*}
\end{table}

\begin{table}[t]
    \centering
    \small
    \caption{Cumulative inference acceleration on a single NVIDIA RTX 4090.
    Latency is the median over 30 measurements.
    Speedup is relative to the original 20-step baseline.
    }
    \label{tab:inference_acceleration}
    \begin{tabularx}{\linewidth}{@{}Xrr@{}}
        \toprule
        \textbf{Configuration} & \tabincell{r}{\textbf{Inference}\\\textbf{time (ms)}} & \textbf{Speedup} \\
        \midrule
        Original inference
        & 1965.98 & $1.00\times$ \\
        + Condition KV caching
        & 512.28 & $3.84\times$ \\
        + Prefill and action-loop CUDA Graphs
        & 364.68 & $5.39\times$ \\
        + ViT FlashAttention 2
        & 296.20 & $6.64\times$ \\
        + Compact KV
        & 250.44 & $7.85\times$ \\
        + Cached action-layer compilation
        & 201.64 & $9.75\times$ \\
        + Reduce denoising steps from 20 to 10
        & \textbf{168.29} & $\mathbf{11.68\times}$ \\
        \bottomrule
    \end{tabularx}
\end{table}

\section{Qualitative Results of Future Imagination}
\label{sec:future_imagination}

\subsection{LIBERO and LIBERO-Plus}

Fig.~\ref{fig:future_imagination} compares future predictions on LIBERO
and LIBERO-Plus across the Spatial, Object, Goal, and Long suites.
The LIBERO-Plus examples include changes in camera viewpoint,
background texture, lighting, and object layout, respectively.
The predictions illustrate anticipated changes in robot pose and
wrist-camera viewpoint under both settings.
The default policy generates actions without generating these future images.

\subsection{Real-Robot Tasks}
\label{sec:real_robot_future_imagination}

Fig.~\ref{fig:coke_live_three_cans} shows three live observations from
the three-can \emph{Coke Restocking} task. Given each observation and its
current picking subtask, Next-WAM accurately predicts the scene
two seconds ahead.

\begin{figure*}[t]
    \centering
    \includegraphics[width=\textwidth]{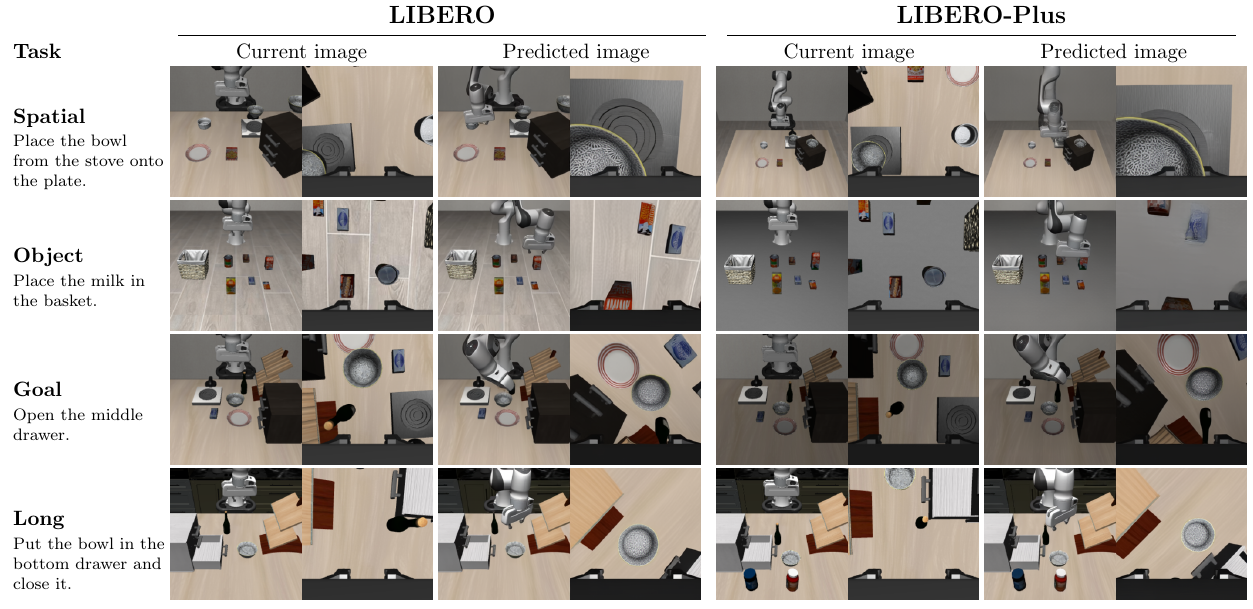}
    \caption{\textbf{Future imagination on LIBERO and LIBERO-Plus.}
    Each row shows a task from one of the four suites, with current
    images and predicted images on LIBERO (left) and LIBERO-Plus
    (right).
    }
    \label{fig:future_imagination}
\end{figure*}

\begin{figure*}[t]
    \centering
    \includegraphics[width=\linewidth]{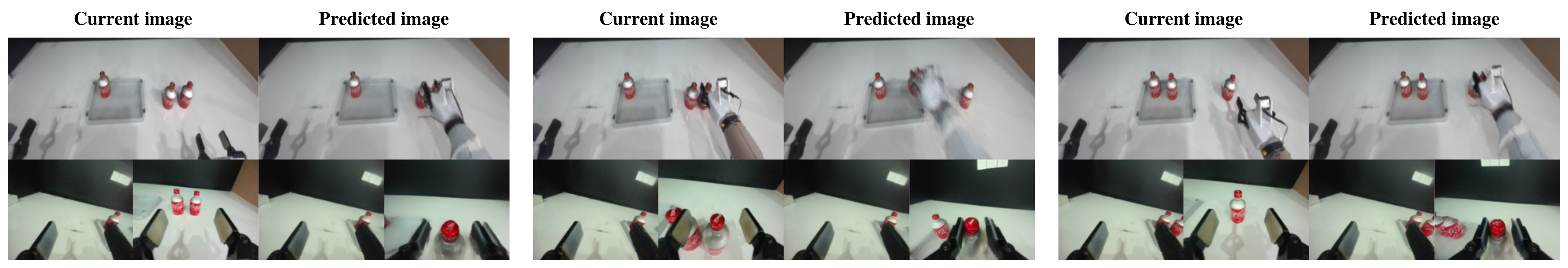}
    \caption{\textbf{Future predictions for restocking the tray to three cans.}
    Each pair shows the current observation (left) and the predicted view
    two seconds later (right). From left to right,
    the subtasks are to pick the third, second, and third can, respectively.
    Each image shows the egocentric view above the two wrist views.}
    \label{fig:coke_live_three_cans}
\end{figure*}


\section{Inference Acceleration}
\label{sec:inference_acceleration}


\noindent\textbf{Experimental setup.}
All experiments use a single NVIDIA RTX 4090 with BF16 precision and batch size 1.
The model receives two conditioning frames at $384 \times 320$ resolution
and a 20-dimensional robot state, and predicts a $30 \times 20$ action
sequence.

\noindent\textbf{Condition caching and graph execution.}
The conditioning branch is independent of the evolving action tokens.
We therefore cache its layer-wise keys and values during the first
denoising step and reuse them throughout subsequent steps, avoiding
repeated evaluation of the 36-layer Lance backbone. We separately capture
the initial conditioning forward pass and the remaining action denoising
loop with CUDA Graphs. The latter includes action encoding, Transformer
computation, output projection, and scheduler updates. Input and KV
buffers are refreshed before graph replay.

\noindent\textbf{Attention optimization and compilation.}
We replace ViT attention with FlashAttention~2 while retaining SDPA for
action attention. We further remove conditioning KV entries that are
inaccessible to action queries. Since these queries share the same
conditioning visibility and use full action self-attention, the compact
representation eliminates the explicit attention mask. Finally, we compile
the cached action layers using \texttt{torch.compile} with
\texttt{mode="default"}, \texttt{fullgraph=True}, and
\texttt{dynamic=False}, completing compilation warm-up before graph capture.

\noindent\textbf{Results.}
Table~\ref{tab:inference_acceleration} summarizes successive experiments
under the same hardware and input specifications. The combined execution
optimizations reduce 20-step inference latency from 1965.98\,ms to
201.64\,ms. Reducing the denoising schedule to 10 steps further lowers
latency to 168.29\,ms, yielding an overall $11.68\times$ speedup.


\FloatBarrier
\end{document}